\documentclass{article}

\usepackage{microtype}
\usepackage{graphicx}
\usepackage{subcaption}
\usepackage{booktabs} 
\usepackage{multirow}
\usepackage{xspace}
\usepackage{nicefrac}

\usepackage{hyperref}

\usepackage[preprint]{icml2026}

\usepackage{amsmath}
\usepackage{amssymb}
\usepackage{mathtools}
\usepackage{amsthm}

\usepackage[capitalize,noabbrev]{cleveref}

\theoremstyle{plain}

\theoremstyle{definition}

\theoremstyle{remark}

\usepackage[textsize=tiny]{todonotes}

\icmltitlerunning{\ours: Fast In-context Representation Encoding For Scaling Tabular PFNs}

\begin{document}

\newcommand{\ours}{\textsc{FirePFN}\xspace}
\let\vec\mathbf

\twocolumn[
  \icmltitle{\textbf{\ours: Fast In-context Representation Encoding For Scaling Tabular PFNs}}



  \icmlsetsymbol{equal}{*}

  \begin{icmlauthorlist}
    \icmlauthor{Felix Koch}{thr,kit}
    \icmlauthor{Sasa Mladenovic}{sor}
    \icmlauthor{Marius Lindauer}{luh}
    \icmlauthor{Benjamin Tischler}{thr,equal}
    \icmlauthor{Marcel Wever}{luh,equal}
  \end{icmlauthorlist}

  \icmlaffiliation{thr}{University of Applied Sciences Rosenheim, Germany}
  \icmlaffiliation{luh}{L3S Research Center, Leibniz University Hannover, Germany}
  \icmlaffiliation{sor}{Sorbonne University, CNRS, LIP6, Paris, France}
  \icmlaffiliation{kit}{Karlsruhe Institute of Technology, Germany}

  \icmlcorrespondingauthor{Felix Koch}{felix.koch@th-rosenheim.de}
  \icmlcorrespondingauthor{Marcel Wever}{m.wever@ai.uni-hannover.de}

  \icmlkeywords{Machine Learning, ICML}

  \vskip 0.3in
]



\printAffiliationsAndNotice{$^\ast$Shared last-authorship}

\begin{abstract}

Tabular foundation models (TFMs) have largely superseded boosted trees on predictive tabular machine learning (ML) tasks. However, their improved predictive performance has come with slower inference times, limiting their scalability to larger datasets. Most proposed approaches to mitigate this issue fail to address its root cause, i.e., the underlying transformer-induced quadratic complexity in the number of rows. Meanwhile, those that tackle row-wise complexity suffer a significant performance drop.
This paper introduces \ours, the first state-of-the-art open-source TFM that scales linearly in the size of training data. Pre-trained solely on synthetic data, \ours\ performs competitively with alternatives such as TabICLv2 or LightPFN, while yielding the lowest end-to-end inference times and scaling to datasets of up to 450M training rows. \ours\ lands on the Pareto-optimality front of major tabular benchmarks: TabArena, TALENT, BeyondArena, and RamanBench. Its scaling capabilities allow it to conduct inference on more than 10 million training rows in a minute.

\end{abstract}

\section{Introduction}

Tables are one of the most common data formats in real-world applications \cite{borisov-ieeennls22a}, yet tabular data tasks were long underrepresented in ML research literature \cite{vanbreugel-icml24a}, and, until recently, they were best handled by boosted-tree approaches \cite{grinsztajn-neurips22a}. Since TabPFN \cite{hollmann-iclr23a}, tabular foundation models have taken the lead, and they now fully cover the speed-to-performance Pareto-optimality front on benchmarks such as TabArena~\cite{erickson-neurips25a} and BeyondArena~\cite{purucker-arxiv26a}.

\begin{figure}[t]
    \centering
    \includegraphics[width=\columnwidth]{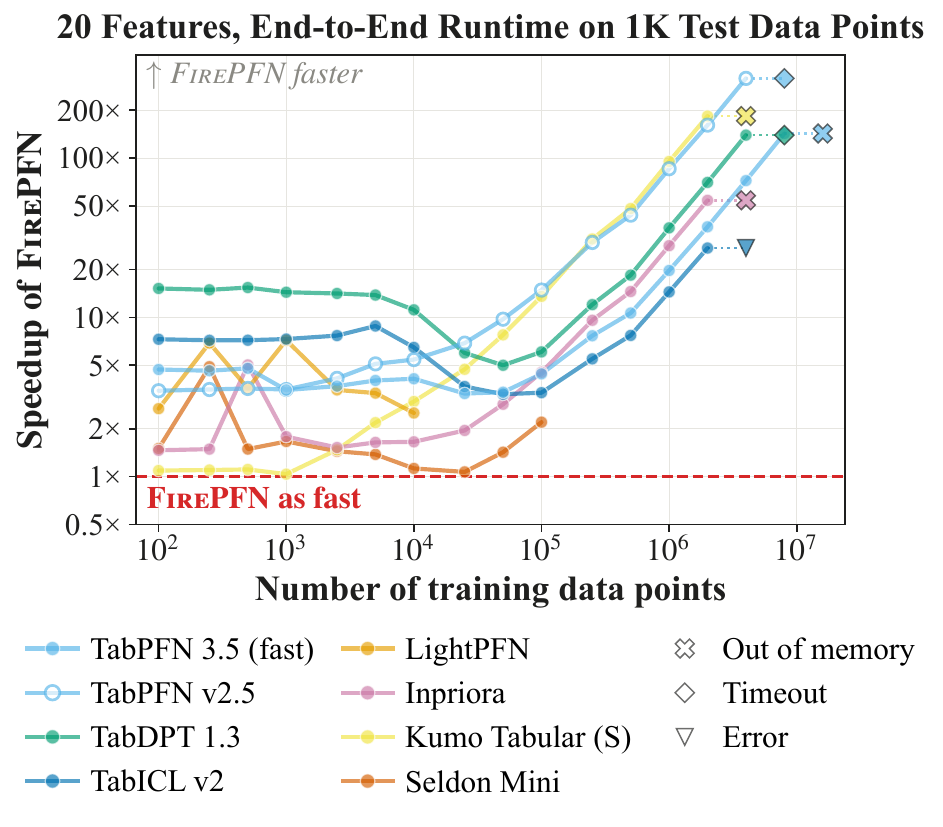}
    \caption{Speedup of \ours over other TFMs on synthetic binary classification tables with $20$ features and $1{,}000$ test rows with a 2h timeout for a single forward pass. Markers at the end of a line denote the manner in which a baseline fails.}
    \label{fig:times_large}
\end{figure}

Unlike traditional ML models, which require task-specific training on a dataset before making predictions on unseen data, TFMs are pre-trained on large amounts of tabular data and can generalize across a wide range of tasks. At inference time, they process both the context (the data traditionally used for training) and query (new, unseen data to predict on) in a single forward pass, without additional model training.

Research on TFMs has focused on improving in two directions: primarily, towards better predictive performance and towards lower end-to-end times. In the case of the latter, the ability to scale to larger tables has been enabled by changes in compression and processing of the table context. Still, the quadratic complexity with respect to the number of table rows induced by transformer-based backbones remains unchanged. Previous attempts to remove the quadratic complexity altogether, by replacing attention with linear-attention or recurrent architectures, came at the cost of substantially lower predictive accuracy \cite{koch-fmsd25a,zeng-icml25a,erickson-neurips25a}. As a result, accurate inference on very large tables remains computationally costly or even infeasible.

\paragraph{Contribution.}
We introduce \ours, a TFM that combines the efficiency of linear-complexity sequence models with the predictive performance of attention-based TFMs by processing the context, which dominates the inference time on large tables, in time linear in the number of context rows. Our contributions are as follows:
\begin{itemize}
    \item We propose an architecture in which a hybrid of state-space and linear attention layers summarizes the labeled context, and each query reads from this summary through a single cross-attention layer, avoiding quadratic attention over the context entirely.
    \item We train \ours exclusively on synthetic data and introduce a context-size bucket schedule in which every optimizer step covers various context sizes, with each size contributing the same number of context rows.
    \item Across TabArena, TALENT, BeyondArena, and Ramanbench, \ours lies on the Pareto front of predictive performance and end-to-end runtime. It is the first linear-scaling TFM to do so, while remaining competitive with attention-based TFMs such as TabICLv2.
    \item \ours performs inference on tables with 10M rows within a minute and is up to $180\times$ faster than other TFMs on tables with 2M context rows, with the speedup growing as tables become larger. Furthermore, \ours is capable of processing up to 450M context rows on a single GPU within 2 hours.
\end{itemize}
We release code, model weights, and the training pipeline of \ours to facilitate further research on scalable TFMs.

\section{Related Work}

Most tabular foundation models, such as TabPFN-3.5~\cite{jager-arxiv26a}, TabICLv2~\cite{qu-icml26a}, Kumo-Tabular~\cite{qu-arxiv26a}, and TabFM \cite{kong-arxiv26a}, are transformer-based in-context learners; their cost grows quadratically with the context length. Recent models reach up to $10^6$ rows on a single GPU, but larger tables and latency-sensitive settings remain a challenge. Related work has taken two different approaches to address these issues. \\

One line of work mitigates these scaling issues while retaining quadratic attention over rows. TabICL \cite{qu-icml25a} introduced a compress-then-ICL architecture, retained in TabICLv2~\cite{qu-icml26a} and adopted by TabPFN-3~\cite{grinsztajn-arxiv26a}, TabPFN-3.5~\cite{jager-arxiv26a}, and Kumo-Tabular~\cite{qu-arxiv26a}: cells are first embedded column-wise, then each row is compressed into a fixed-size latent representation, independent of the number of features, before a transformer performs ICL over the row embeddings.

LoopICL~\cite{balef-arxiv26a} follows a complementary direction by leveraging weight sharing and repeatedly applying a single transformer block, allowing to control the compute cost. ElTab~\cite{komisarczyk-arxiv26b} trains a looped transformer with supervision at randomly sampled exits, so that one model serves several predefined compute budgets. TabSwift~\cite{liu-icml26a} introduces a mechanism to opt out layer-wise during inference. \\

A second set of approaches tackles the low inference speed and table size limitations of purely transformer-based architectures by introducing linear-scaling elements. TabFlex~\cite{zeng-icml25a} substitutes the softmax attention in TabPFN with linear attention. This substitution drastically reduced inference times and enabled training in larger contexts, improving predictive accuracy for larger tables by allowing processing of more data. \citet{zeng-icml25a} also conducted experiments with recursive context aggregation with Mamba \cite{gu-arxiv23a}, showing inferior performance. Building on this, \citet{koch-fmsd25a} introduced a bidirectional Mamba approach for context aggregation in TabPFN, showing that a bidirectional scan significantly improves the overall performance. Although their approach could scale to larger contexts, the performance was significantly lower than attention-based approaches, likely due to the inherent causal structure of recurrent components. Other ideas combined the attention-based architectures with linear-scaling models into hybrids to overcome performance issues of recurrent architectures with attention. Tydra~\cite{komisarczyk-arxiv26a} re-introduces softmax attention between layers of \cite{koch-fmsd25a}, showing significant performance gains with smaller models and faster inference. FEAT \cite{song-arxiv26a} pairs convolutional gated linear attention with a bidirectional Mamba-2 \cite{dao-icml24a} layer, keeping the model linear throughout the context. SomTab \cite{wang-arxiv26a} also extends the idea of combining a set-ordered version of Mamba with attention-based scans in the enriched context. \\

Overall, the literature points to a trade-off between more expressive attention-based approaches with quadratic complexity in table size and less expressive approaches with linear complexity. Re-introducing attention-based parts into linear backbones has shown performance improvements, but these approaches still fail to be Pareto-optimal on standardized benchmarks like TabArena \cite{erickson-neurips25a}. With \ours, we combine compression-then-ICL structures (context-representation encoding into a 1-layer cross-attention ICL phase; see Section~\ref{sec:model_architecture}) with the scaling of linear models to retain performance while retaining feasible end-to-end times on larger contexts. Our approach lands on the Pareto-optimality front of major tabular benchmarks.

\section{Problem Definitions}\label{sec:problem}

\paragraph{Tabular classification.} We consider a table of $N$ rows and $m$ columns, in which each row corresponds to a data point described by a feature vector $\vec{x} \in \mathbb{R}^m$ and each column to a feature. Each data point is associated with a class label $y \in \{1, \dots, K\}$, drawn from an unknown conditional distribution $p(y \mid \vec{x})$. The rows are split into a labeled context $\mathcal{D}_\mathrm{ctx} = \{(\vec{x}_i, y_i)\}_{i=1}^{c}$ which plays the role of the training set, and $q = N-c$ unlabeled queries $X_{\mathrm{qry}}= \{\vec{x}_j\}_{j=c+1}^{N}$, which play the role of the test set. The task is to predict the class distribution $p(y_j \mid \vec{x}_j, \mathcal{D}_\mathrm{ctx})$ for every query $x_j$. In contrast to classical supervised learning, the number of features $m$, the number of classes $K$, and the semantics of the columns vary from table to table.

\paragraph{Prior-data fitted networks (PFN).} Generalizing the Bayesian view of supervised learning, prior-data fitted networks \cite{muller-iclr22a,hollmann-iclr23a} approximate the posterior predictive distribution
$$
p(y \mid x, \mathcal{D}_\mathrm{ctx}) = \int p(y \mid x, \phi)\, p(\phi \mid \mathcal{D}_\mathrm{ctx})\, \mathrm{d}\phi
$$
given a prior over data-generating mechanisms $\phi$, e.g., structural causal models, without explicitly computing the integral. More specifically, a network $q_\theta$ receives the context and queries as input; $q_\theta$ is trained on synthetic tables $(\mathcal{D}_\mathrm{ctx}, X_\mathrm{qry}, Y_\mathrm{qry})$ sampled from the prior by minimizing the expected negative log-likelihood on the queries. Its minimizer coincides with the posterior predictive distribution of the prior~\cite{muller-iclr22a}. Once trained, such a tabular foundation model (TFM) predicts all query labels on a new table in a single forward pass conditioned on $\mathcal{D}_\mathrm{ctx}$ and $X_\mathrm{qry}$ via in-context learning (ICL) without any gradient update to the model's weights. 

\paragraph{Structural Properties.} Since the context is a set rather than a sequence and the queries are exchangeable, a TFM should additionally satisfy two structural properties: (i) invariance of its predictions with respect to permutations of the context rows and (ii) independence of each query's prediction from all other queries, the latter guaranteeing that predictions do not depend on the composition of the test set.

\paragraph{Computational complexity.}
Representing each row by a $d$-dimensional embedding, the dominant cost of current TFMs with state-of-the-art performance lies in the aggregation of information across rows, as most tabular classification scenarios have a small test set relative to the number of training data points. Solely Transformer-based TFMs~\cite{hollmann-iclr23a,qu-icml25a,qu-icml26a} compute pairwise interactions between the context rows and the queries to the context, which incurs a cost of $\mathcal{O}\big( (c^2 + cq)d \big)$ per layer and thus renders the cost quadratic in the context size $c$.

For models attending across rows on the cell level, such as TabPFN~\cite{hollmann-iclr23a}, this cost is additionally multiplied by the number of features $m$. Linear-attention and state-space alternatives~\cite{zeng-icml25a,koch-fmsd25a} reduce the aggregation cost to $\mathcal{O}((c+q) d)$ but have so far fallen short of attention-based TFMs in predictive performance. Beyond that, recurrent state-space models process the rows in a fixed order and therefore violate property (i), which can only be restored approximately, e.g., by bidirectional scans and randomized row orders. Our goal is to construct a TFM whose context aggregation scales linearly in the context size $c$ while retaining the predictive performance of attention-based TFMs, so that the overall cost is dominated by linear terms in $N$ data points whenever the test data are much smaller than the training data ($q \ll c$).

\section{\ours}\label{sec:method}
\ours is a prior-data fitted in-context learner for tabular classification designed so that the entire context processing, from individual rows embedding to the aggregation of information across them, scales linearly in the number of rows. To bridge the gap between the efficiency of linear-complexity sequence models and the predictive performance of attention-based TFMs, \ours decouples the processing of the context from the prediction for the queries: instead of quadratic self-attention, a hybrid of state-space and linear-attention layers summarizes the labeled context once, after which each query retrieves the information relevant to its prediction from this summary through a single cross-attention layer, at a cost linear in $c$ per query. Consequently, and in contrast to transformer-based TFMs, the cost of in-context learning grows only linearly with the size of the context, while the prediction for each query remains independent of all other queries. As for other TFMs, all predictions are obtained in a single forward pass without any gradient update at inference time.

\subsection{Model Architecture}
\label{sec:model_architecture}

\begin{figure}[t]
    \centering
    \includegraphics[scale=0.45]{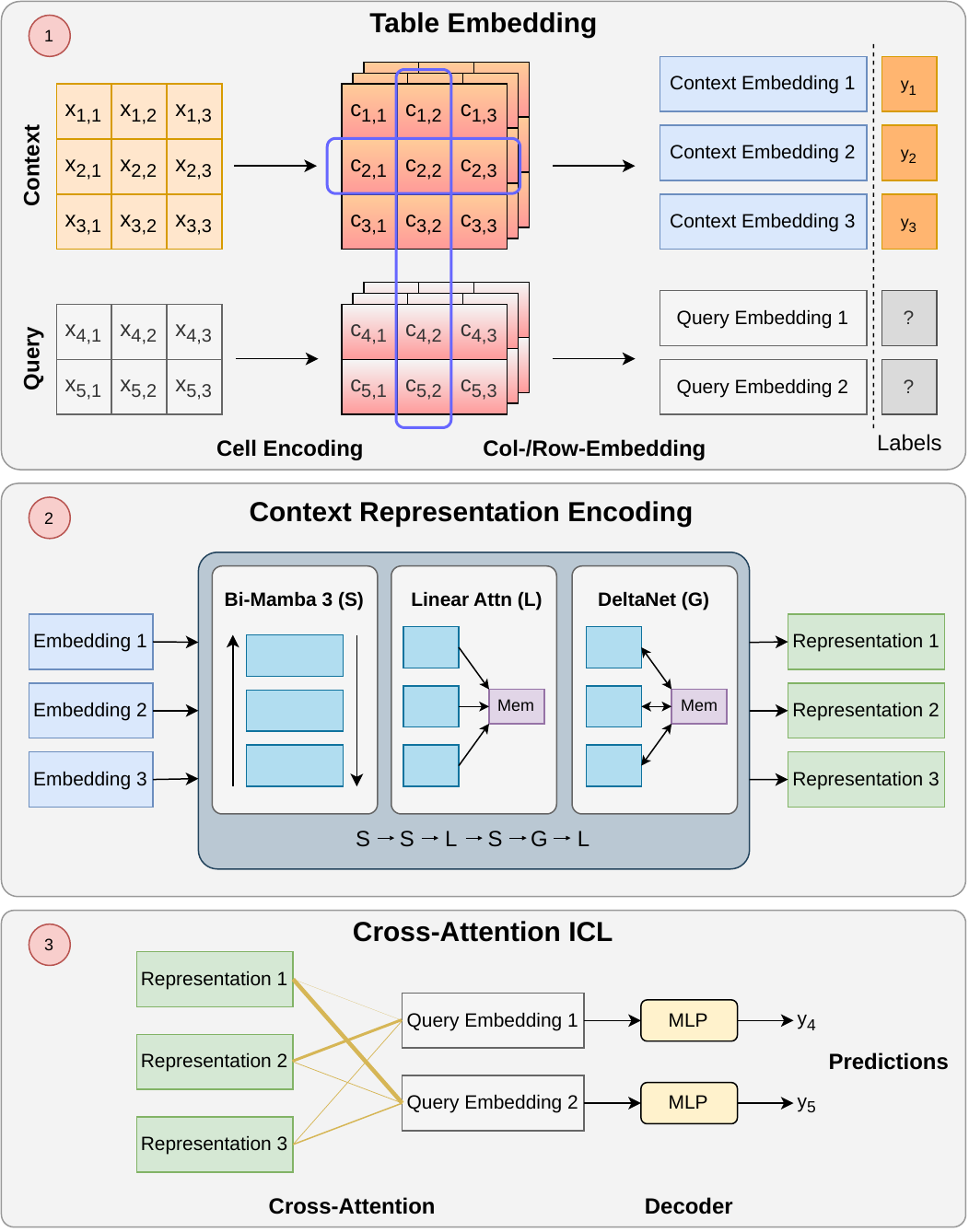}
    \caption{Architectural overview of \ours.}
    \label{fig:architecture}
\end{figure}

The architecture of \ours follows the principle that every row is embedded and the context is aggregated in linear time, while the only interaction between queries and context is a single, lightweight cross-attention layer. As illustrated in Figure~\ref{fig:architecture}, a table passes through three stages: (1) a pretrained table encoder maps each row, regardless of the number of features, to a fixed-size embedding, (2) a context encoder, i.e., a hybrid backbone of state-space and linear-attention layers, processes only the labeled context rows and produces a representation of the context, and (3) in the prediction stage, each query reads from this representation through cross-attention, followed by a decoder that outputs the class probabilities. In the following we describe the three stages in this order.

\paragraph{Input normalization.} Operating on each column separately and using only statistics of the context rows, the model (i) applies z-score standardization to every numeric feature (stabilized by $10^{-6} $ to avoid divisions by $\sigma = 0$), (ii) clips the result to $\left[-100,100\right]$, and (iii) soft-clips outliers beyond robust $4\sigma$ bounds via $x \rightarrow \log(1+x)$, where the bounds are obtained by a two-pass ClipSigma(4) estimate as in the preprocessing of Kumo-Tabular~\cite{qu-arxiv26a}. Missing values are passed through and imputed with the context mean inside the encoder, which additionally learns a missingness embedding. Within a batch, tables are zero-padded to the widest table, and padded columns are masked out of the encoder's row-wise attention.

\paragraph{Table encoder.} To obtain a row representation independent of the number of features, we adopt the table embedding of the large Kumo-Tabular classifier~\cite{qu-arxiv26a} (release v1.0.1), which we load unchanged and run without gradients during inference. Each cell is embedded with sinusoidal features at 32 frequencies, and columns are processed in feature groups of three that wrap around the table's columns, such that a shared linear projection maps each group to one token per column. The encoder comprises six blocks, which alternate between two attention steps. Column-wise attention operates across rows as induced set attention~\cite{lee-icml19a}: 256 inducing points attend to the context rows with a log-length temperature, after which every row attends to these inducing points. Row-wise attention, on the other hand, operates across columns, letting 4 readout tokens and the column tokens attend to each other with rotary position embeddings~\cite{su-neurocomputing24a} over columns and a gated log-length temperature. Every block uses 4 heads, QK-RMSNorm per head, and a GELU MLP with expansion factor 2. Since the encoder is target-aware, it adds a label embedding to the context rows. Finally, the 4 readout tokens of dimension 256 are RMS-normalized and concatenated into a 1024-dimensional row embedding, whose width directly determines the backbone width, so that no further projection is required.

\paragraph{Label embedding.} Mirroring the ICL stage of TabICL~\cite{qu-icml25a}, we add a one-hot encoding of the label (10 classes), mapped by a linear layer, to the embedding of each context row before it enters the backbone; the query rows receive no label information.

\paragraph{Context representation encoding.} Previous approaches apply their linear-complexity backbones to both the training data points and the test data points \cite{zeng-icml25a,koch-fmsd25a}, which we found to hurt predictive performance. Instead, the backbone of \ours processes only the sequence of context row embeddings coming from the table encoder, producing a context representation encoding that captures the context rows and their interactions.

The backbone consists of six pre-norm residual blocks (LayerNorm~\cite{ba-arxiv16a}) of width $1024$, each containing exactly one sequence mixer and no separate MLP sub-layer. The output projections of all blocks are rescaled by $\nicefrac{1}{\sqrt{6}}$ at initialization. Beyond that, we observed that a backbone consisting solely of recurrent layers or solely of linear-attention variants is not sufficiently expressive, and therefore interleave three types of mixers in the order [S,S,L,S,G,L]:
\begin{description}
    \item[Bidirectional state-space block (S).] Following the construction of Hydra~\cite{hwang-neurips24a}, we combine a forward and a time-reversed scan, each using the Mamba-3~\cite{lahoti-iclr26a} SISO scan with data-dependent state transition and trapezoidal discretization. We use a state size of 64, an expansion factor of 2 (inner width 2048), a head dimension of 64 (32 heads), and a depthwise convolution with kernel size 7; rotary embeddings within the scan are disabled, and the step size $\Delta t$ is clamped to [0,1].
    \item[Linear-attention block (L).] Non-causal linear attention~\cite{katharopoulos-icml20a} with the ELU+1 feature map and 8 heads relates all context rows to each other, followed by a sigmoid output gate. To avoid division by near-zero normalizers, the normalizer is bounded from below by an absolute floor of $10^{-4}$ and a relative floor of 0.05.
    \item[Bidirectional Gated DeltaNet block (G).] Gated DeltaNet~\cite{yang-iclr25a} with 8 heads, key dimension 64, and value expansion 2, made bidirectional in the same way as the S block by summing a forward and a flipped pass.
\end{description}
Our rationale for this combination is that the S blocks capture long-range dependencies along the sequence, the L blocks model pairwise interactions between rows more directly, and the delta-rule updates on the G block allow selectively overwriting stored associations. Since the recurrences of the S and G blocks depend on the order of the rows, \ours satisfies Property~(i) of Section~\ref{sec:problem} only approximately; shifted row orders can alleviate order dependence and provide another lever for ensembling.

\paragraph{ICL with cross-attention.}

For the in-context learning stage, the query-row embeddings and the backbone outputs are first passed through separate linear alignment projections. A single cross-attention layer~\cite{vaswani-neurips17a} with 4 heads then uses each query embedding as a query and the label-informed context representation encoding as keys and values, applying LayerNorm to both the queries and the keys/values. As queries attend exclusively to the context and never to other queries, the prediction for each query row is independent of all other query rows, satisfying Property~(ii) of Section~\ref{sec:problem}. To keep attention sharpness stable across context sizes, the queries are scaled by a length-aware temperature $\alpha_h \log n_{\mathrm{ctx}}$ with a learnable $\alpha_h$ per head \citep{nakanishi-arxiv25a}, initialized so that the temperature equals 1 at $n_{\mathrm{ctx}}=1024$.
Finally, an MLP maps the attended representation to logits, which we center by subtracting their mean over classes. This leaves the softmax unchanged, while removing a direction in the logits that receives no gradient and could otherwise drift.

\subsection{Prior and Pretraining}
\label{sec:prior}

\paragraph{Prior.} To ensure comparability to TabICLv2~\cite{qu-icml26a}, we pretrain \ours exclusively on synthetic tables drawn from its graph-based structural causal model (SCM) prior, which extends the SCM prior of TabPFN~\cite{hollmann-iclr23a} by ideas from TabICL~\cite{qu-icml25a}. In the first pretraining phase, we sample tables with 2048 rows, between 1 and 200 features, and between 2 and 10 classes, drawing the context size uniformly from [200, 1024] and using the remaining 1024 to 1848 as queries. Tables flagged as unlearnable by the predictability filter of the prior are discarded. 

In the second phase, we sample contexts of varying context sizes from the prior in binned-size microbatches, doubling the context sizes while halving the number of datasets sampled of that size, as described in the subsequent paragraph.

\paragraph{Context-size buckets.} To progressively expose \ours to large contexts without degrading performance on smaller ones, the second phase composes every optimizer step of $K=8$ buckets of tables with geometrically decreasing context size and geometrically increasing count. More specifically, bucket $k \in \{  0,\ldots, K-1 \}$ contains
$$
B_k = B_0 \cdot 2^{k}\: \text{tables with context size}\: c_k = c_{\max} \cdot 2^{-k},
$$
where $B_0 = 8$ and $c_max=2^{15} = 32,768$ such that the context sizes range from $c_0=32,768$ down to $c_{K-1}=c_{\max} \cdot 2^{-(K-1)} = 256$. As $B_k \cdot c_k = B_0 \cdot c_{\max} = 2^{18}$ is constant across buckets, every bucket contributes the same number of context rows, and a single optimizer step thus comprises $2,040$ tables with 2.1M context rows in total.

\paragraph{Optimization.} We minimize the cross-entropy on the query rows with label smoothing~\cite{szegedyV-cvpr16a} of $0.01$, using AdamW~\cite{loshchilov-iclr19a} with a peak learning rate of $10^{-4}$, a linear warm-up over 200 epochs and a cosine decay over 1000 epochs. The weight decay is set to $0.02$ and raised to $0.2$ for the query and the key weights of the cross-attention and linear-attention layers to stabilize training. Gradients are clipped to a norm of $1.0$, and training uses bf16 mixed precision. Distributed over 4 NVIDIA B300 GPUs with 32 tables per GPU, i.e., a global batch of 128 tables, and 32 optimizer steps per epoch, \ours has been trained on roughly 53.1M tables.

\subsection{Inference}\label{sec:inference}

At inference time, our scikit-learn-like interface applies, in order, normalization, removal of constant features, outer clipping, feature scaling, and, for tables with more than 200 features, selection of the 200 features with the highest ANOVA F-score. Problems with more than 10 classes are hierarchically decomposed into a balanced-class tree, recurively dividing the data points into subsets of classes until the subset comprises at most 10 classes, which performs slightly worse than ECOCs in our internal evaluation but comes with better runtime properties.

\subsection{Computational Complexity}
\label{sec:complexity}

In the notation of Section~\ref{sec:problem}, the row encoder scales linearly in $N$ owing to its induced set attention over rows. Since all mixers of the context representation encoding backbone are linear regarding the number of context rows, the context representation encoding stage has a complexity of $\mathcal{O}(c)$. The ICL stage, consisting of one cross-attention layer, has a complexity of $\mathcal{O}(c \cdot q)$ and therefore remains quadratic in the number of table rows in theory; in practice, however, its cost is dominated by the context length whenever $q \ll c$. The inference costs can be bounded given a fixed context length by processing the queries in batches of fixed size.

\section{Experiments}

We evaluate \ours across several benchmarks and settigns to assess its strengths and limitations relative to other tabular foundation models and to tree-based methods.

\subsection{Experiment Setup}

\paragraph{Evaluation criteria} We evaluate \ours in terms of (i) predictive performance, (ii) end-to-end runtime, and (iii) scalability to large tables.

\paragraph{Benchmarks} Our evaluation covers four established tabular benchmarks: TabArena~\cite{erickson-neurips25a}, a general-purpose benchmark consisting of curated real-world IID datasets; TALENT~\cite{ye-arxiv24b}, a broader general-purpose benchmark; BeyondArena~\cite{purucker-arxiv26a}, which extends TabArena beyond IID as well as to larger datasets and more diverse data types; and RamanBench~\cite{koddenbrock-arxiv26a}, a domain-specific benchmark of Raman spectroscopy data. Additionally, we use synthetic tables to assess scalability to context sizes beyond those covered by these benchmarks.

\paragraph{Baselines}

As TFM baselines, we select models that are competitive in terms of runtime, most of which are, or were until recently, Pareto-optimal on the benchmarks above: Kumo Tabular Small~\cite{qu-arxiv26a}, TabPFN~3.5 Fast~\cite{jager-arxiv26a}, Seldon Mini~\cite{neuralk2026seldon}, Inpriora~\cite{inpriora2026}, and LightPFN~\cite{ottoboni-arxiv26a}, which has so far been the fastest TFM according to the official TabArena results. Beyond that, we include TabICLv2~\cite{qu-icml26a}, which inspired parts of our approach and, alongside Kumo-Tabular, LightPFN, and \ours, is one of the few fully open-source TFMs, as well as its main competitor TabPFN~2.5~\cite{grinsztajn-arxiv25a}. Finally, we compare against tree-based models, which were the gold standard in tabular machine learning before the advent of TFMs and typically scale more efficiently: CatBoost~\cite{prokhorenkova-neurips18a}, LightGBM~\cite{ke-neurips17a}, XGBoost~\cite{chen-kdd16a}, and Random Forest~\cite{breiman-mlj01a}.

Since not every model can be applied to every benchmark dataset, e.g., due to memory requirements on large tables or the lack of support for more than 10 classes, we follow the protocol of TabArena~\cite{erickson-neurips25a} and BeyondArena~\cite{purucker-arxiv26a} and impute the results of failed runs with those of a default Random Forest.

\paragraph{TFM configuration} Most TFMs support ensembling, i.e., aggregating the predictions of multiple estimators, the number of which is typically a hyperparameter. To ensure a fair comparison, we evaluate every model with a single estimator and keep all other hyperparameters at their defaults.

\paragraph{Hardware} We perform all evaluations on NVIDIA DGX nodes equipped with $8\times$ NVIDIA B300 GPU with 268GB of VRAM, 128 CPU cores, and 2TB of RAM out of which we only use a single GPU for every TFM and 15 CPU cores for tree-based baseline models.

\paragraph{Context Cap} LightPFN and Seldon Mini cap their context at 50k and 200k data points, respectively. Although \ours maintains stable ICL performnace with contexts of up to 500k data points in the benchmarks and also produces stable predictions over longer synthetic contexts as in the scaling experiments, we cap the context at a stratified random subset of 100k data points for the benchmark evaluations. We do this as a precaution: the current model is preliminary and was pretrained on contexts of at most 32k rows, so longer contexts lie outside its training distribution.

\subsection{Results}

\begin{figure}[t]
    \centering
    \includegraphics[scale=0.58]{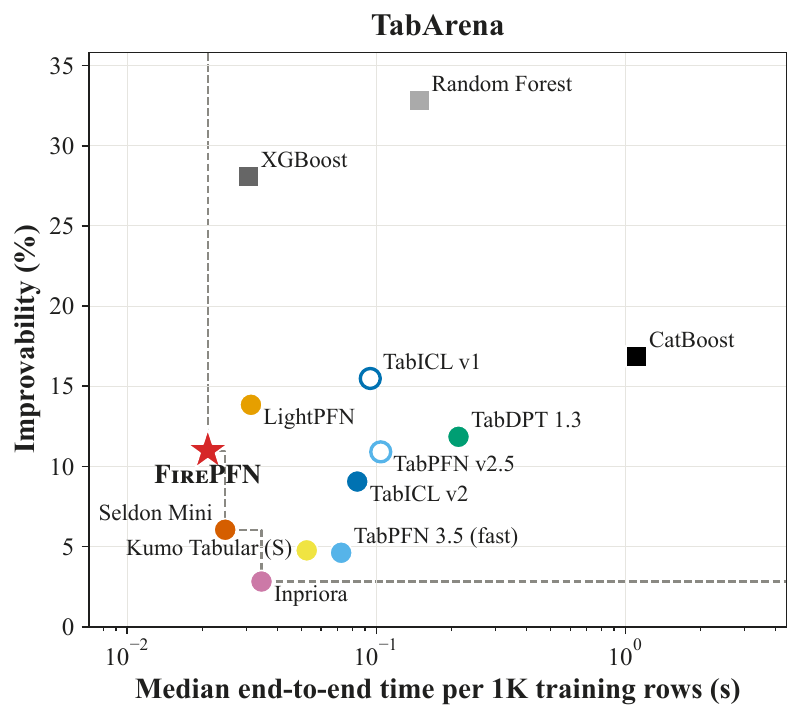}
    \caption{Pareto front for the end-to-end time (log-scaled) and improvability of tree-based models and fast foundation models on the TabArena \cite{erickson-neurips25a} benchmark. The end-to-end time denotes the fitting and inference time of the models. The improvability is defined by $\text{avg}(\frac{\text{err} - \text{best}}{\text{err}} \times 100\%$). \ours\ lies on the Pareto-optimal front, outperforming all alternatives in speed, while maintaining competitive predictive performance.}
    \label{fig:tabarena_pareto}
\end{figure}
\begin{figure*}[t]
    \centering
    \includegraphics[scale=0.6]{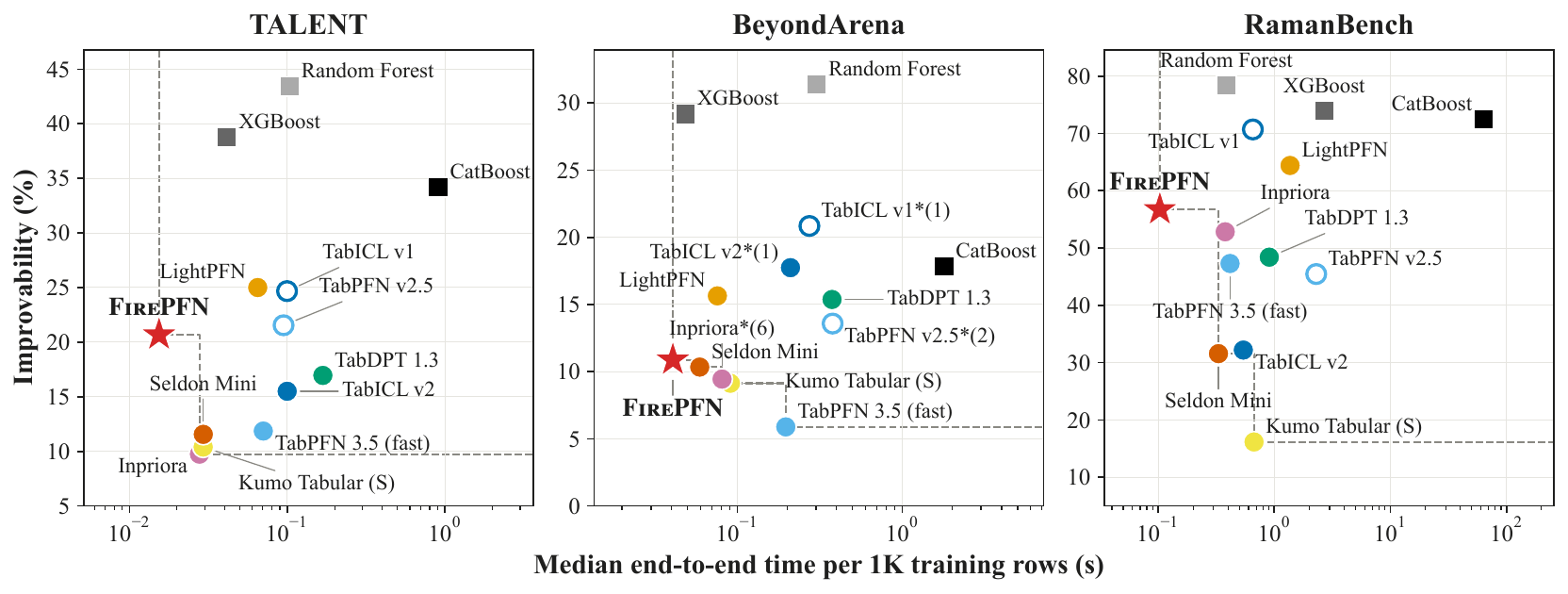}
    \caption{Pareto-front for the TALENT \cite{ye-arxiv24b}, BeyondArena \cite{purucker-arxiv26a}, and RamanBench \cite{koddenbrock-arxiv26a} benchmarks. Round markers are for TFMs and squared markers indicate tree-based methods. The grey line marks the Pareto-optimality front with respect to the improvability and model training time per 1K data points. The improvability is defined by $\text{avg}(\frac{\text{err} - \text{best}}{\text{err}} \times 100\%)$. Asterisks (n) indicate that n datasets were imputed with RandomForest.}
    \label{fig:pareto_combined}
\end{figure*}

\paragraph{\ours\ is Pareto-optimal on all benchmarks.} Figure~\ref{fig:tabarena_pareto} shows the Pareto front on the TabArena benchmark plotting improvability against media end-to-end runtime per 1K data points, while Figure~\ref{fig:pareto_combined} shows results for the three other benchmarks: TALENT, RamanBench, and BeyondArena. Across all benchmarks, \ours\ places on the Pareto-optimality front with the lowest median end-to-end time per 1K data points and performs competitive to model with a transformer-based backbone.

\begin{figure}[t]
    \centering
    \includegraphics[width=\columnwidth]{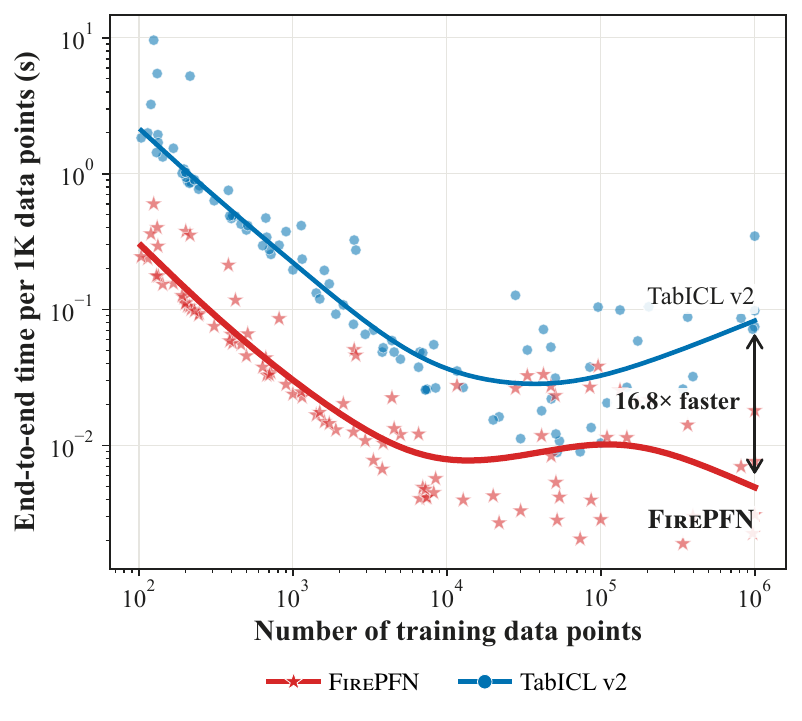}
    \caption{Comparison of scaling time per 1K data points to predict of \ours\ against TabICLv2. Each point corresponds to one dataset from the BeyondArena benchmark, as it contains the largest tables. Lines: robust LOWESS fit in log–log space; dotted: extrapolation with the trend's slope over the last decade.}
    \label{fig:scaling_beyondarena}
\end{figure}

\paragraph{\ours outscales other TFMs.} Compared to approaches that rely solely on context compression such as TabICLv2, the end-to-end time of \ours\ scales nearly linearly with respect to the size of the table, as shown in Figure~\ref{fig:scaling_beyondarena}. At first, the average end-to-end time per 1K data points drops, as the initialization costs are proportionally high. Around $10^4$ to $10^5$ training data points, we observe a shift: as we scale up to one million training data points, the end-to-end time per 1K data points steadily increases for TabICLv2, while it stays nearly constant for \ours, i.e., \ours\ scales nearly linearly (deviations partly stem from larger BeyondArena tables also having more features). We observe that \ours\ is faster than TabICLv2 on nearly all tables, and the projected trends suggest that the speedup increases further for tables over one million rows.

\begin{figure}[t]
    \centering
    \includegraphics[width=\columnwidth]{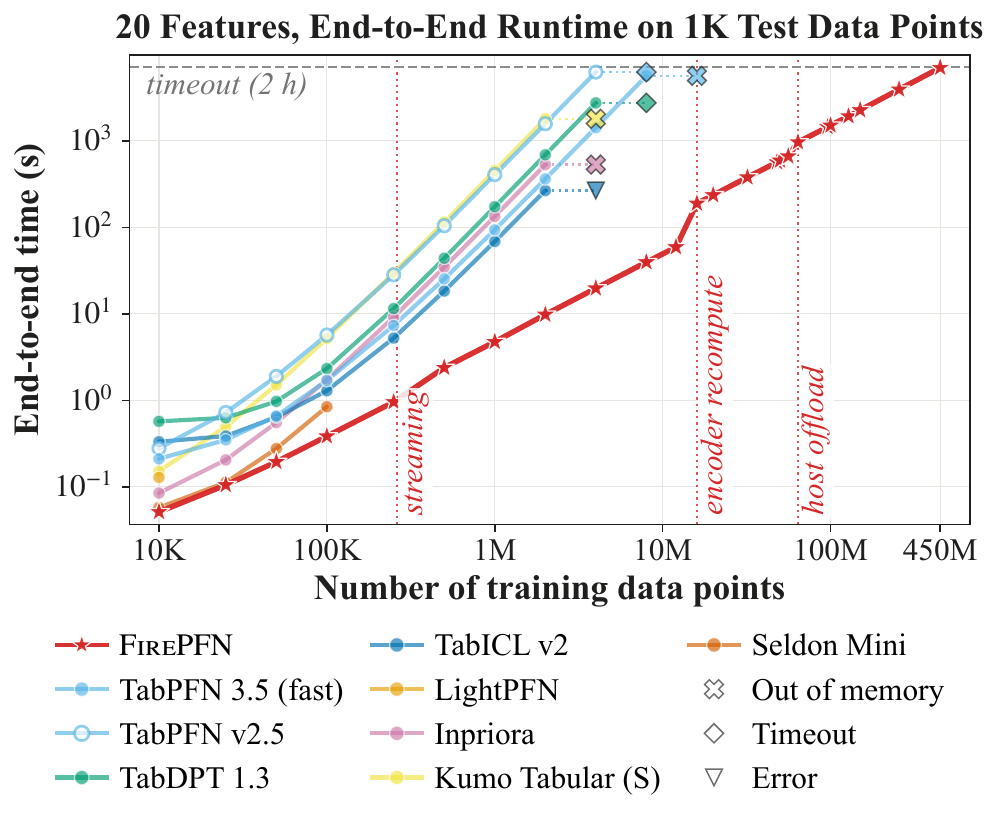}
    \caption{\ours\ end-to-end times (incl. fit and predict) relative to other TFMs, measured for binary classification on synthetic data. Datasets comprise 20 features, a variable number of training data points, and 1000 test data points. The vertical lines indicate techniques of \ours\ used when the context reaches a certain threshold of rows. A timeout was set to 7200s (2 hours). We cut off the scaling graph for models that either run into errors or cut off the maximum context at that number of rows (in this experiment, \ours context size is uncapped).}
    \label{fig:speedup_synthetic}
\end{figure}

Additionally, we compare \ours\ to other TFMs on synthetically generated datasets with a fixed number of features and test data points to visualize the linear scaling of our in-context representation encoding backbone. Figure~\ref{fig:speedup_synthetic} visualizes the linear scaling of \ours\ regarding the context rows compared to other TFMs on the Tabarena Pareto-optimal front. While all alternative TFMs reach their timeouts between 1M and 10M rows, \ours\ scales up to 120M rows in under 20 minutes. We observe that \ours\ outperforms all other TFMs in terms of speed. Additionally, the figure shows three different techniques to make \ours\ suitable for very large contexts, namely streaming, encoder recompute, and host offloading. For each technique, the plot shows that a jump in inference time occurs when a certain threshold is reached, but the overall scaling stays in the linear region.

\subsection{Limitations}

While \ours\ advances the speed and scalability of TFMs, its predictive performance does not yet match that of the strongest current models, such as Kumo-Tabular~\cite{qu-arxiv26a} and TabPFN-3.5~\cite{jager-arxiv26a}. Other, slower models are likely to outperform it as well. We did not include these in our experiments, as they would not have provided additional insights. Closing this performance gap is a promising direction for future work. Furthermore, \ours\ is currently limited to classification tasks, and extending it to regression remains future work. The architecture also has steep memory requirements for contexts beyond 10 million rows, particularly at high feature dimensionality. On our hardware, this is currently the main obstacle to pushing the scaling boundaries further. Finally, we observed that the increase in inference time for larger contexts comes mainly from the encoder. More efficient row and column embeddings could reduce the processing time for large tables.


\subsection{Reproducibility}

To ensure full reproducibility of the findings presented in the paper, we release all artifacts required to replicate our results. We open-source the complete codebase on \href{https://github.com/LUH-AI/FirePFN}{GitHub}\footnote{\url{https://github.com/LUH-AI/FirePFN}}. This includes the code for pretraining \ours, the evaluation pipeline, and the configurations used for all benchmark experiments. In addition, we make the pretrained model weights publicly available so that practitioners can apply \ours directly without the substantial compute cost of pretraining from scratch. 

The other components of our pipeline are also openly accessible. 
The prior used to generate the synthetic pretraining data was open-sourced by \citet{qu-icml26a} and the frozen encoder on which \ours builds is publicly available as well \cite{qu-arxiv26a}. Together, these resources allow others to reproduce every stage of our pipeline, from data generation through pretraining to evaluation, and to build on \ours in future work.

\section{Conclusion}

In a major shift from established transformer-based TFM paradigms with quadratic attention mechanisms, \ours\ introduces a set of linear components to model context interactions.
Owing to this linear backbone, \ours\ positions itself as the fastest and most scalable tabular foundation model by a significant margin, while retaining competitive predictive performance with state-of-the-art models.
While the current generation of TFMs struggles with tables of over 1 million rows and slows notably at such scales, \ours\ can deliver predictions for tens to hundreds of millions of rows in minutes.
\ours\ provides a basis for future work on very large structured data, unlocking new possibilities towards foundation models that are not only accurate, but fast and scalable.

\section*{Acknowledgements}
Marcel Wever and Marius Lindauer acknowledge funding by the European Union (ERC, ``ixAutoML'', grant no.101041029). Views and opinions expressed are however those of the author(s) only and do not necessarily reflect those of the European Union or the European Research Council Executive Agency. Neither the European Union nor the granting authority can be held responsible for them. \\
Sasa Mladenovic acknowledges funding by the French National Research Agency (ANR-23-CE23-0035) and the German Research Foundation (DFG; LI 2801/7-1), through project \textsc{Opt4DAC}.

\clearpage
\bibliography{strings,lib,proc,refs}

@article{ba-arxiv16a,
      title={Layer Normalization}, 
      author={J. Ba and J. Kiros and G. Hinton},
      year={2016},
      journal={arXiv:1607.06450 [stat.ML]},
}

@article{breiman-mlj01a,
  title        = {Random Forests},
  author       = {L. Breiman},
  year         = 2001,
  journal      = mlj,
  volume       = 45,
  pages        = {5--32},
}

@inproceedings{chen-kdd16a,
  title        = {{XGBoost}: {A} Scalable Tree Boosting System},
  author       = {T. Chen and C. Guestrin},
  pages        = {785--794},
  crossref     = {kdd16},
}

@article{gu-arxiv23a,
    author = {A. Gu and T. Dao},
    title = {Mamba: Linear Time Sequence Modeling with Selective State Spaces},
    journal = {arXiv:2312.00752 [cs.LG]},
    year = {2023}
}

@inproceedings{hollmann-iclr23a,
  title        = {Tab{PFN}: A Transformer That Solves Small Tabular Classification Problems in a Second},
  author       = {N. Hollmann and S. M{\"u}ller and K. Eggensperger and F. Hutter},
  crossref     = {iclr23},
}

@inproceedings{katharopoulos-icml20a,
  author       = {A. Katharopoulos and
                  A. Vyas and
                  N. Pappas and
                  F. Fleuret},
  title        = {Transformers are RNNs: Fast Autoregressive Transformers with Linear Attention},
  crossref     = {icml20},
  pages        = {5156--5165},
}

@inproceedings{ke-neurips17a,
  title        = {LightGBM: A Highly Efficient Gradient Boosting Decision Tree},
  author       = {G. Ke and Q. Meng and T. Finley and T. Wang and W. Chen and W. Ma and Q. Ye and T.-Y. Liu},
  crossref     = {nips17},
}

@inproceedings{lee-icml19a,
  title        = {Set Transformer: A Framework for Attention-based Permutation-Invariant Neural Networks},
  author       = {J. Lee and Y. Lee and J. Kim and A. Kosiorek and S. Choi and Y. Teh},
  year         = 2019,
  crossref     = {icml19},
}

@inproceedings{loshchilov-iclr19a,
  title        = {Decoupled Weight Decay Regularization},
  author       = {I. Loshchilov and F. Hutter},
  crossref     = {iclr19},
}

@inproceedings{muller-iclr22a,
  title        = {Transformers Can Do {B}ayesian Inference},
  author       = {S. M{\"u}ller and N. Hollmann and S. Arango and J. Grabocka and F. Hutter},
  crossref     = {iclr22},
}

@inproceedings{prokhorenkova-neurips18a,
  title        = {CatBoost: Unbiased Boosting with Categorical Features},
  author       = {L. Prokhorenkova and G. Gusev and A. Vorobev and A. Dorogush and A. Gulin},
  pages        = {6639–6649},
  crossref     = {neurips18},
}

@article{su-neurocomputing24a,
  author       = {J. Su and
                  M. Ahmed and
                  Y. Lu and
                  S. Pan and
                  W. Bo and
                  Y. Liu},
  title        = {RoFormer: Enhanced transformer with Rotary Position Embedding},
  pages        = {127063--127063},
  journal      = {Neurocomputing},
  year         = {2024},
  publisher    = {Elsevier},
}

@inproceedings{vaswani-neurips17a,
  title        = {Attention is All you Need},
  author       = {A. Vaswani and N. Shazeer and N. Parmar and J. Uszkoreit and L. Jones and A. Gomez and L. Kaiser and I. Polosukhin},
  publisher    = {Curran Associates, Inc.},
  crossref     = {nips17},
}

@inproceedings{yang-iclr25a,
title={Gated Delta Networks: Improving Mamba2 with Delta Rule},
author={S. Yang and J. Kautz and A. Hatamizadeh},
crossref={iclr25},
year={2025},
}

@inproceedings{vanbreugel-icml24a,
author={B. van Breugel and M. van der Schaar},
title={Why Tabular Foundation Models Should Be a Research Priority},
crossref={icml24},
}

@inproceedings{dao-icml24a,
  title={Transformers are {SSM}s: Generalized Models and Efficient Algorithms Through Structured State Space Duality},
  author={T. Dao and A. Gu},
  crossref={icml24},
  year={2024}
}

@proceedings{iclr19,
  title        = {Proceedings of the International Conference on Learning Representations ({ICLR}'19)},
  year         = 2019,
  booktitle    = {The Seventh International Conference on Learning Representations ({ICLR}'19)},
  note         = {Published online: \url{iclr.cc}},
  organization = {ICLR},
}

@proceedings{iclr22,
  title        = {Proceedings of the International Conference on Learning Representations ({ICLR}'22)},
  year         = 2022,
  booktitle    = {The Tenth International Conference on Learning Representations ({ICLR}'22)},
  note         = {Published online: \url{iclr.cc}},
  organization = {ICLR},
}

@proceedings{iclr23,
  title        = {Proceedings of the International Conference on Learning Representations ({ICLR}'23)},
  year         = 2023,
  booktitle    = {The Eleventh International Conference on Learning Representations ({ICLR}'23)},
  note         = {Published online: \url{iclr.cc}},
  organization = {ICLR},
}

@proceedings{iclr25,
  title        = {Proceedings of the International Conference on Learning Representations ({ICLR}'25)},
  year         = 2025,
  booktitle    = {The Thirteenth International Conference on Learning Representations ({ICLR}'25)},
  note         = {Published online: \url{iclr.cc}},
  organization = {ICLR},
}

@proceedings{icml19,
  title        = {Proceedings of the 36th International Conference on Machine Learning ({ICML}'19)},
  year         = 2019,
  booktitle    = {Proceedings of the 36th International Conference on Machine Learning ({ICML}'19)},
  publisher    = {Proceedings of Machine Learning Research},
  volume       = 97,
  editor       = {K. Chaudhuri and R. Salakhutdinov},
}

@proceedings{icml20,
  title        = {Proceedings of the 37th International Conference on Machine Learning ({ICML}'20)},
  year         = 2020,
  booktitle    = {Proceedings of the 37th International Conference on Machine Learning ({ICML}'20)},
  publisher    = {Proceedings of Machine Learning Research},
  volume       = 98,
  editor       = {H. {Daume III} and A. Singh},
}

@proceedings{icml24,
  title = {Proceedings of the 41st International Conference on Machine Learning ({ICML}'24)},
  booktitle = {Proceedings of the 41st International Conference on Machine Learning ({ICML}'24)},
  publisher    = {PMLR},
  series       = {Proceedings of Machine Learning Research},
  year = {2024},
  volume       = 251,
  editor = {R. Salakhutdinov and Z. Kolter and K. Heller and A. Weller and N. Oliver and J. Scarlett and F. Berkenkamp}
}

@proceedings{kdd16,
  title        = {Proceedings of the 22nd {ACM} {SIGKDD} International Conference on Knowledge Discovery and Data Mining ({KDD}'16)},
  year         = 2016,
  booktitle    = {Proceedings of the 22nd {ACM} {SIGKDD} International Conference on Knowledge Discovery and Data Mining ({KDD}'16)},
  publisher    = acm,
  editor       = {B. Krishnapuram and M. Shah and A. Smola and C. Aggarwal and D. Shen and R. Rastogi},
}

@proceedings{neurips18,
  title        = {Proceedings of the 31st International Conference on Advances in Neural Information Processing Systems ({N}eur{IPS}'18)},
  year         = 2018,
  booktitle    = {Proceedings of the 31st International Conference on Advances in Neural Information Processing Systems ({N}eur{IPS}'18)},
  publisher    = curran,
  editor       = {S. Bengio and H. Wallach and H. Larochelle and K. Grauman and N. Cesa{-}Bianchi and R. Garnett},
}

@proceedings{nips17,
  title        = {Proceedings of the 31st International Conference on Advances in Neural Information Processing Systems ({N}eur{IPS}'17)},
  year         = 2017,
  booktitle    = {Proceedings of the 31st International Conference on Advances in Neural Information Processing Systems ({N}eur{IPS}'17)},
  publisher    = curran,
  editor       = {I. Guyon and U. von Luxburg and S. Bengio and H. Wallach and R. Fergus and S. Vishwanathan and R. Garnett},
}

@inproceedings{szegedyV-cvpr16a,
  author = {C. Szegedy and V. Vanhoucke and S. Ioffe and J. Shlens and Z. Wojna},
  title = {Rethinking the Inception Architecture for Computer Vision},
  booktitle = {2016 {IEEE} Conference on Computer Vision and Pattern Recognition,{CVPR}},
  pages = {2818--2826},
  publisher = {{IEEE} Computer Society},
  year = {2016},
}

@article{balef-arxiv26a,
  title={LoopICL: Looping a single transformer block to solve tabular tasks},
  author={A. Balef and K. Eggensperger},
  journal={arXiv:2609.36108 [cs.LG]},
  year=2026
}

@article{borisov-ieeennls22a,
  title = {Deep Neural Networks and Tabular Data: A Survey},
  author = {V. Borisov and T. Leemann and K. Seßler and J. Haug and M. Pawelczyk and G. Kasneci},
  journal = {IEEE Transactions on Neural Networks and Learning Systems},
  volume = {35},
  number = {6},
  pages = {7499--7519},
  year = 2022
}

@article{erickson-neurips25a,
  title={Tabarena: A living benchmark for machine learning on tabular data},
  author={Erickson, Nick and Purucker, Lennart and Tschalzev, Andrej and Holzmüller, David and Desai, Prateek and Salinas, David and Hutter, Frank},
  booktitle = {Proceedings of the 38th International Conference on Advances in Neural Information Processing Systems ({N}eur{IPS}'25)},
  year = 2025
}

@inproceedings{grinsztajn-neurips22a,
  title={Why do tree-based models still outperform deep learning on typical tabular data?},
  author={L. Grinsztajn and E. Oyallon and G. Varoquaux},
  booktitle = {Proceedings of the 35th International Conference on Advances in Neural Information Processing Systems ({N}eur{IPS}'22)},
  year = 2022
}

@article{grinsztajn-arxiv25a,
  title={Tabpfn-2.5: Advancing the state of the art in tabular foundation models},
  author={L. Grinsztajn and K. Flöge and O. Key and F. Birkel and P. Jund and B. Roof and B. Jäger and D. Safaric and S. Alessi and A. Hayler and M. Manium and R. Yu and F. Jablonski and S. Hoo and A. Garg and J. Robertson and M. Bühler and V. Moroshan and L. Purucker and C. Cornu and L. Wehrhahn and A. Bonetto and B. Schölkopf and S. Gambhir and N. Hollmann and F. Hutter},
  journal={arXiv:2511.08667 [cs.LG]},
  year={2025}
}

@article{grinsztajn-arxiv26a,
  title = {{TabPFN-3}: Technical Report},
  author = {L. Grinsztajn and K. Flöge and O. Key and F. Birkel and P. Jund and B. Roof and M. Manium and S. Hoo and M. Bühler and A. Garg and D. Safaric and J. Robertson and B. Jäger and S. Alessi and A. Hayler and V. Moroshan and L. Purucker and P. Singer and A. Arazi and J. Siems and J. Metzen and G. Grab and N. Erickson and S. Guo and E. Kalfon and S. Bing and D. Salinas and C. Cornu and L. Wehrhahn and D. Kriuchkova and K. Kaya and L. Sidhoum and M. Salmon and J. Chen and M. Hulsebos and Y. LeCun and S. Müller and B. Schölkopf and S. Gambhir and N. Hollmann and F. Hutter},
  journal={arXiv.2605.13986 [cs.LG]},
  year = 2026,
}

@inproceedings{hwang-neurips24a,
  title={Hydra: Bidirectional state space models through generalized matrix mixers},
  author={S. Hwang and A. Lahoti and R. Puduppully and T. Dao and A. Gu},
  booktitle = {Proceedings of the 37th International Conference on Advances in Neural Information Processing Systems ({N}eur{IPS}'24)},
  pages={110876--110908},
  year={2024}
}

@article{jager-arxiv26a,
  title={TabPFN-3.5: Technical Report},
  author={B. Jäger and N. Erickson and L. Grinsztajn and F. Birkel and K. Flöge and O. Key and K. Kaya and J. Kübler and A. Frankel and T. Schröder and A. Garg and J. Metzen and D. Salinas and S. Bing and K. Collins and T. Çelik and V. Balazadeh and L. Sidhoum and T. Pereda and B. Roof and A. Tschalzev and S. Guo and P. Singer and L. Purucker and J. Robertson and M. Salmon and P. Jund and J. Chen and D. Kriuchkova and A. Cahu and E. Kalfon and A. Hayler and G. Grab and V. Monteiro and L. Wehrhahn and D. Safaric and C. Cornu and A. Arazi and R. Grace and S. Alessi and M. Manium and B. Schölkopf and Y. LeCun and M. Hulsebos and S. Gambhir and N. Hollmann and F. Hutter},
  journal={arXiv:2609.17895 [cs.LG]},
  year={2026}
}

@article{koch-fmsd25a,
  title={State-Space Models for Tabular Prior-Data Fitted Networks},
  author={F. Koch and M. Wever and F. Raisch and B. Tischler},
  journal={1st ICML Workshop on Foundation Models for Structured Data},
  year = 2025
}

@article{koddenbrock-arxiv26a,
  title={RamanBench: A Large-Scale Benchmark for Machine Learning on Raman Spectroscopy},
  author={M. Koddenbrock and C. Lange and R. Legner and M. Jäger and M. Kögler and M. Bournazou and P. Neubauer and F. Biessmann and E. Rodner},
  journal={arXiv:2605.02003 [cs.LG]},
  year={2026}
}

@article{komisarczyk-arxiv26a,
  title={Tydra: An efficient hybrid model for tabular data},
  author={M. Komisarczyk and S. Mathur and M. Kraus and S. Natarajan and K. Kersting},
  journal={arXiv:2608.21199 [cs.LG]},
  year = 2026
}

@article{komisarczyk-arxiv26b,
  title={ElTab: Elastically Looped Tabular Transformers},
  author={M. Komisarczyk and S. Mathur and M. Kraus and S. Natarajan and K. Kersting},
  journal={arXiv:2610.41819 [cs.LG]},
  year = 2026
}

@article{kong-arxiv26a,
  title={Tab{FM}: A zero-shot foundation model for tabular data},
  author={W. Kong and E. Ilan and S. Nie and T. Narayan and R. Sen and Y. Zhou and D. Fu and S. Oymak and A. Das},
  journal={arXiv:2609.37959 [cs.LG]},
  year = 2026
}

@inproceedings{lahoti-iclr26a,
  title={Mamba-3: Improved sequence modeling using state space principles},
  author={A. Lahoti and K. Li and B. Chen and C. Wang and A. Bick and Z. Kolter and T. Dao and A. Gu},
  title = {Proceedings of the International Conference on Learning Representations ({ICLR}'26)},
  year = 2026,
  booktitle = {The Fourteenth International Conference on Learning Representations ({ICLR}'26)},
  note = {Published online: \url{iclr.cc}},
  organization = {ICLR},
}

@inproceedings{liu-icml26a,
  title={TabSwift: An Efficient Tabular Foundation Model with Row-Wise Attention},
  author={S. Liu and H. Ye},
  journal={Proceedings of the 43rd International Conference on Machine Learning ({ICML}'26)},
  year = 2026
}

@misc{inpriora2026,
  title = {Inpriora: A Pretrained Tabular Foundation Model for Classification and Regression},
  author  = {Y. Liu and B. Wu and W. Qiu and W. Liu and Z. Cheng and J. Zhang and T. Zheng and M. Wang and X. Fu and X. Fu and Y. Cheng and W. Wang and N. Wang},
  year = {2026},
  howpublished = {\url{https://github.com/ai-for-data/inpriora}}
}

@misc{neuralk2026seldon,
  author       = {{Neuralk-AI}},
  title        = {Seldon: A Tabular Foundation Model},
  year         = {2026},
  url          = {https://huggingface.co/Neuralk-AI/seldon},
  note         = {Accessed: 2026-11-25}
}

@techreport{ottoboni-arxiv26a,
  title  = {{LightPFN} 1.5: Native categoricals, quantile regression, and fast portable inference under 5 million parameters},
  author = {G. Ottoboni},
  year = 2026,
  url ={https://github.com/GioOtto/LightPFN/blob/main/paper/LightPFN15_report.pdf}
}

@article{purucker-arxiv26a,
  title={Beyond IID: How general are tabular foundation models, really?},
  author={L. Purucker and A. Tschalzev and N. Erickson and G. Blayer and D. Holzmüller and A. Arazi and A. Pfefferle and M. Tajjar and G. Varoquaux and F. Hutter},
  journal={arXiv:2606.30410 [cs.LG]},
  year={2026}
}

@inproceedings{qu-icml25a,
  title={Tab{ICL}: A tabular foundation model for in-context learning on large data},
  author={J. Qu and D. Holzmüller and G. Varoquaux and M. Morvan},
  booktitle = {Proceedings of the 42nd International Conference on Machine Learning ({ICML}'25)},
  year = 2025
}

@inproceedings{qu-icml26a,
  title={Tab{ICL}v2: A better, faster, scalable, and open tabular foundation model},
  author={J. Qu and D. Holzmüller and G. Varoquaux and M. Morvan},
  journal={Proceedings of the 43rd International Conference on Machine Learning ({ICML}'26)},
  year = 2026
}

@article{qu-arxiv26a,
  title={NVIDIA Kumo Tabular: Pushing the Accuracy-Efficiency Frontier for Tabular Prediction},
  author={J. Qu and V. Hudovernik and M. Jurkovič and C. Lorenz and D. Holzmüller and F. Lopez and D. Gordeev and A. Nitta and R. Bendias and A. Wong and V. Jain and V. Kothapalli and G. Junior and J. Leskovac and M. Fey},
  journal={arXiv:2611.23001 [cs.LG]},
  year = 2026
}

@article{song-arxiv26a,
  title={{FEAT}: A Linear-Complexity Foundation Model for Extremely Large Structured Data},
  author={Z. Song and T. Qian and L. Chen and Y. Li and Z. Hu and B. Fang and Y. Song and J. Zhao and S. Zhang and T. Li},
  journal={arXiv:2603.16513 [cs.LG]},
  year = 2026
}

@article{wang-arxiv26a,
  title={SOMTab: Set-Order Mamba for Efficient Tabular In-Context Learning},
  author={H. Wang and S. Zhang and W. Ma},
  journal={arXiv:2608.27882 [cs.LG]},
  year={2026}
}

@article{ye-arxiv24b,
  title={A closer look at deep learning methods on tabular datasets},
  author={H. Ye and S. Liu and H. Cai and Q. Zhou and D. Zhan},
  journal={arXiv:2407.00956 [cs.LG]},
  year={2024}
}

@inproceedings{zeng-icml25a,
  title = {TabFlex: Scaling Tabular Learning to Millions with Linear Attention},
  author = {Y. Zeng and T. Dinh and W. Kang and A. Müller},
  booktitle = {Proceedings of the 42nd International Conference on Machine Learning ({ICML}'25)},
  year = 2025
}

@article{nakanishi-arxiv25a,
  author       = {K. Nakanishi},
  title        = {Scalable-Softmax Is Superior for Attention},
  journal      = {arXiv:2501.19399 [cs.CL]},
  year         = {2025},
}

@STRING{acm     = "ACM Press" }

@STRING{curran  = "Curran Associates" }

@STRING{elsevier = "Elsevier"}

@STRING{ieee = "IEEE" }

@STRING{is      = "Informatik-Spektrum" }

@STRING{mlj		= "Machine Learning Journal"}

@STRING{neurocomputing = "Neurocomputing"}

@STRING{pmlr    = "Proceedings of Machine Learning Research"}

@STRING{sigkdd  = "SIGKDD Explorations"}
\bibliographystyle{icml2026}

\newpage
\appendix
\onecolumn

\end{document}